\pdfoutput=1 % arXiv: force pdfLaTeX
\documentclass[11pt]{article}
\usepackage[natbib]{gsilva-preprint} % add: quantum, code

\title{The Grand Challenge of NeuroAI: Human Understanding of the Brain, the Mind, and Thinking Machines}
\author{Gabriel A. Silva}
\affil{Department of Bioengineering and Department of Neurosciences\\
Institute for Neural Computation and Kavli Institute for Brain and Mind\\
University of California San Diego\\
Email: \href{mailto:gsilva@ucsd.edu}{gsilva@ucsd.edu}}
\gspdfmeta{Grand Challenge of NeuroAI: Human Understanding of the Brain, the Mind, and Thinking Machines}{Gabriel A. Silva}

\begin{document}
\maketitle

\begin{abstract}
NeuroAI is a bidirectional research program, in which principles of neurobiological computation and neurophysiology are used to design and inform artificial intelligence (AI), while, reciprocally, artificial neural networks serve as formal, testable models of brain function and aspects of cognition. The  thesis we propose here is that NeuroAI should advance our own human understanding of ourselves, of the brain, the mind, and thinking machines, by which we mean machines built to do what, in us, is called thinking, in silicon or in any other substrate. The Grand Challenge for NeuroAI is continued deep technical progress, matched by a scientific and philosophical understanding of what that progress means for ourselves and the thinking machines we build. Within this framing, the purpose of NeuroAI is not AI per se, but rather human understanding. The central premise is the difference between being given an answer and understanding it. A machine can give us a correct answer that we can confirm, but understanding why it is correct is work we have to do ourselves. As one example of such a research effort, we discuss a proposal to probe emergence in biological and artificial neural systems using functional-analytic Schwartz distributions. 

\end{abstract}

%\tableofcontents

In the broadest sense, NeuroAI refers to a bidirectional research program at the intersection of neuroscience and artificial intelligence (AI), in which principles of neurobiological computation and neurophysiology are used to design and inform AI, while, reciprocally, artificial neural networks serve as formal, testable models of brain function and aspects of cognition \citep{zador2023catalyzing,nasem2024exploring,zador2024neuroai,zador2026neuroai,monaco2026brain,natmachintell2024new}. Depending on the authors, this covers a broad continuum from the study and development of algorithms and learning theory to the design of neuromorphic and other event-driven hardware, even extending into `wetware', such as the exploration of brain organoids and other emerging synthetic biological intelligence platforms \citep{mead1990neuromorphic,kagan2022vitro,patel2025computational,zador2026neuroai}. The term itself is recent. It appeared in a conference name in 2019, in an institutional program at Cold Spring Harbor in 2020, and in the peer-reviewed literature in a handful of publications by 2023, although the usage has been inconsistent, often with unrelated intents \citep{ramaswamy2019neuroai,sandoval2020neuroai,isensee2019automated,zador2023catalyzing,momennejad2023rubric}.  

Collectively, the NeuroAI literature assumes, implicitly in some cases and directly in others, a condition of commensurability between neurobiological and artificial neural systems. The connection between the two is a shared mathematical and computational vocabulary and language associated with foundational concepts and computational primitives, such as objective functions, learning rules, architectures, and optimization and reward principles. The claim is that a functional understanding and insights about one map to, or lead to, increased functional understanding and insights about the other \citep{kriegeskorte2015deep,hassabis2017neuroscience,richards2019deep,zador2023catalyzing,doerig2023neuroconnectionist}, although this is not universally accepted (see the next section below). This approach has a long history that goes back to early attempts at formalizing and linking human thought, logic, and mathematics \citep{boole1847mathematical,boole1854investigation}.

Our intent in this Grand Challenge commentary is to motivate the field from a human-centric perspective and offer one example of such a research program. We propose here that NeuroAI should advance our own human understanding of ourselves, of the brain, the mind, and thinking machines, by which we mean machines built to do what, in us, is called thinking, in silicon or in any other substrate. We assume at least a shared mathematical language capable of describing both, so that approaches developed on one are applicable to the other. The case study we introduce below is an example that requires this. Whether what thinking machines do is the same thing we do is a stronger form of the commensurability introduced above, and should be approached as part of what is to be understood, not as a premise. The term `human understanding' here is used in two simultaneous ways to mean we are the ones who must understand, and we ourselves are what is to be understood, alongside the thinking machines we build. What we learn and understand about computation, algorithms, the brain, the mind, and AI needs to be (human) tractable, not an algorithmic black box, and not AI-understandable but human-incomprehensible. The goal of NeuroAI should \textit{not} be an exercise aimed at developing or discovering new or better algorithms and architectures strictly in the service of more capability or some future super-powerful or more efficient AI or superintelligence. Our central premise is the difference between being given an answer and understanding it. Being given a prediction that is proven true, a complete description, or a correct answer is not by itself understanding.

This perspective differs in emphasis from much of the recent literature, in which understanding the brain is primarily a means to more capable or efficient AI. Here the order is reversed. AI is an approach, and human understanding is the objective. It requires AI not to be `Artificial Intelligence' but rather, as has been argued by Rita J. King, `Applied Imagination' \citep{king2007,Alvarez2018}. In this case, it is imagination applied pragmatically in a way that serves our curiosity and understanding, and the synthesis of new ideas, not the pursuit of capability for its own sake.

\section*{A New Label with a Long History}

Although the term is recent, its ideas trace back to the first formal theories of neural computation in the 1940s. McCulloch and Pitts modeled the biological neuron as an all-or-none summation-and-threshold unit and showed that networks of such units could realize any expression of propositional logic \citep{mcculloch1943logical}.  Their work subsequently contributed directly to the foundations of computing. Von Neumann’s report on the EDVAC, one of the world's earliest electronic computers, described the machine’s logical organization in terms of McCulloch–Pitts neurons and cited no other work, and Kleene’s analysis of networks of the McCulloch-Pitts model developed into the theory of finite automata \citep{vonneumann1945first,kleene1956representation}. In 1958, Rosenblatt introduced the perceptron, published as a probabilistic model of information storage in the brain, which established that the connection weights of a network could be learned from experience rather than specified by hand, the principle on which virtually all subsequent artificial neural networks, including modern frontier large language models, are based \citep{rosenblatt1958perceptron}.  Hubel and Wiesel’s receptive-field hierarchy in visual cortex \citep{hubel1962receptive} was abstracted into Fukushima’s neocognitron and, combined with backpropagation, evolved into the convolutional networks on which modern machine vision was built \citep{werbos1974beyond,fukushima1980neocognitron,rumelhart1986learning,lecun1989backpropagation,krizhevsky2012imagenet}. The idea that thought might be computation predates even these origins. Hobbes, Leibniz, and Boole each proposed that reasoning and logic could be rendered as calculation, and the theory of computability developed by Gödel, Church, and Turing in the 1930s provided the mathematics that McCulloch and Pitts explicitly drew from \citep{hobbes1651leviathan,leibniz1666dissertatio,boole1854investigation,godel1931uber,church1936unsolvable,turing1936computable,mcculloch1943logical}. Several of these foundational works were proposed as accounts of human thought and the brain, not as engineering alone. Tom Griffiths' recent book provides a superb discussion from a cognitive science perspective on the history and relationship between mathematics, the mind, and AI \citep{griffiths2026laws}.

The exchange between neuroscience, machine learning, and AI has been intermittent, and much of machine learning has proceeded without reference to neuroscience or biology. More recently, however, a number of authors have called for renewed systematic integration between the relevant fields \citep{marblestone2016toward,hassabis2017neuroscience,richards2019deep}. In the neuroscience-to-AI direction, much of the recent literature is focused on engineering objectives aimed at using what is known about the brain to close gaps in the capability of AI, including its interaction with the physical world, continual and adaptive learning, and improved efficiencies in data and energy \citep{zador2023catalyzing,durstewitz2025what,kudithipudi2025neuromorphic,mathis2026leveraging,zador2026neuroai}. Specific examples include a credit-assignment principle derived from models of cortical circuits \citep{song2024inferring}, dendritic architectures that provide standard artificial neural networks with far fewer parameters and more efficient learning \citep{chavlis2025dendrites}, and planning modules for large language models patterned on component processes of human planning \citep{webb2025brain}. A smaller subset of work is exploring if neuroscience can contribute to AI safety \citep{mineault2024neuroai}. In the AI-to-neuroscience direction, researchers have shown that the temporal-difference error associated with reinforcement learning is present in the phasic firing of midbrain dopamine neurons \citep{sutton1988learning,montague1996framework,schultz1997neural}, and its distributional generalization has been shown in dopamine neurons and their striatal targets \citep{dabney2020distributional,lowet2025opponent,sousa2025multidimensional}. Neuron-specific backpropagation-like signals have been reported in the dendrites of cortical neurons during learning \citep{francioni2026vectorized}. Deep networks can serve as quantitative models of neural systems, from task-optimized models of the ventral visual stream \citep{yamins2014performance} and sensory cortex \citep{yamins2016using} to a connectome-constrained model of the fly visual system \citep{lappalainen2024connectome} and a foundation model of mouse visual cortex \cite{wang2025foundation}. 

On the other hand, not all investigators agree with the correspondence between neuroscience and AI. Some authors argue that predictive successes underdetermine mechanism \citep{jonas2017could,saxe2021deep,guest2023logical}. Related are criticisms about the inferential link between a model that describes or can reproduce measured brain data and the claim that the brain actually computes the way the model does \citep{guest2023logical,guest2026metatheory}. Another version of this argument is that mappings that attempt to connect how models compute versus how the brain carries out computations can manufacture correspondences between systems that, in fact, compute quite differently \citep{saxe2021deep}. A different critical set of arguments proposes that any commensurability or correspondence between neuroscience and AI may not be robust \citep{schaeffer2022free}. For example, networks identical in their target tasks, architecture, and training data, but initialized with different random seeds, can result in divergent internal representations \citep{mehrer2020individual}. If the collective constraints of objectives, learning, and architecture do not specify internal representations, then the descriptive formalisms that supposedly bridge neuroscience and AI may be insufficient. Yet another set of criticisms targets behavioral gaps as the basis for challenging mechanistic interpretations and assumptions. If artificial networks do not behave like the brain, then the neuroscience-to-AI direction has not actually provided AI the substance of biological intelligence, and what the AI-to-neuroscience direction is modeling is not the brain \citep{geirhos2020shortcut,bowers2023deep}.  Lastly, a more fundamental objection concerns neuroscience itself, independent of AI. Brette \citeyearpar{brette2019coding} argues that neural coding is a metaphor at odds with the causal organization of the brain, and Buzs\'aki \citeyearpar{buzsaki2019brain} that the brain is not an input-output device that represents the external world but is a self-organized system whose internally generated activity acquires meaning through action. By extension, if either is correct, the vocabulary of codes and representations by which the brain and artificial networks are compared only has meaning as a metaphor or analogy, and any presumption of commensurability is fundamentally misguided and cannot be used as evidence of a common mechanism. 

Most of these arguments object, in one way or another, to the stronger claim introduced above, that the brain and artificial networks compute in the same way, or to inferring it from a model's predictive success. The other set of objections questions whether the existing shared mathematical vocabulary is adequate. The framing we build in this commentary assumes neither one. In fact, the objections collectively strengthen our central theme that any inferences or extrapolations from model predictions or descriptive vocabulary are not, by themselves, understanding.

\section*{Emergence in Neural Systems as a Case Study}
Of all the open questions facing NeuroAI, one of the most critical and foundational arises from the fact that computational and systems neuroscience is at a theoretical impasse. The quantity and quality of available data, from mapping connectomes to simultaneous recordings of thousands of neurons, to the control of individual neurons in neural circuits via optogenetics and other approaches, have outpaced the ideas and concepts that can interpret them \citep{marder2015understanding,fregnac2017big}. In particular, the dynamical and computational origins of \textit{emergent} functions of the brain and mind cannot be identified from more data and circuit-level descriptions alone for a specific reason: data are measurements of a system's internal state and so form part of its internal description, and an internal description, however complete, cannot by itself identify the emergent structure it generates. Such an understanding must occur from a perspective `outside' the system itself. A practical example of this is Jonas and Kording's \citeyearpar{jonas2017could} application of standard neuroscience analysis methods and approaches to a simulated microprocessor where every transistor state was available. The analyses could not recover how the microprocessor worked, even though its function is known by design. Theory and simulations built entirely from existing concepts, formalisms, and ideas now in use within neuroscience inherit the same limitation, because they necessarily reproduce and describe the internal description but do not step outside it. What is needed are ideas and concepts about neural representation, computation, and dynamics that cannot be formulated, let alone tested, based solely on the theoretical descriptions currently in use. 

Emergent effects of complex systems are, broadly speaking, observable phenomena in the system that are not present in and cannot be inferred from an understanding of the system’s constituent components in isolation \citep{anderson1972more,strogatz2022fifty,rizi2026what}. This is often expressed as the ‘whole is more than the sum of its parts’. Aspects of learning and cognition, emotions, self-awareness, and consciousness are examples of emergence in the brain and mind from (at least in part) the physics, cell biology, and physiology of constituent neurons, neural circuits, and interconnected brain regions. A detailed understanding of the physics and mathematics of how emergent effects occur is still the subject of intense scientific and philosophical debate and research. As of yet, there are no broadly accepted mathematical models, frameworks, or even rigorous definitions that capture, describe, and predict emergence across physically distinct complex systems, including the brain, the mind, or networks \citep{artime2022origin,krakauer2026large}, although a number of conceptual and technical frameworks have been proposed \citep[see for example][among other works]{bedau1997weak,rosas2020reconciling,Li2025Categorical}. This has direct consequences for the problem of neural representation (what patterns of neural activity mean, what they compute, and how they contribute to cognition; \citealp{baker2022three}) and for the corresponding problem of mechanistic interpretability in artificial neural networks \citep{kar2022interpretability}. In both cases, the objective is to identify a collective (emergent)
property of the system, but there is no accepted theory of how to identify it from a description of the parts. This is most acute in the artificial case, because there every weight and activation is available to the investigator but the problem remains \citep{belinkov2022probing,sharkey2025open}. 

The challenge is closure. From a physical perspective, a description is closed if it is self-contained, in the sense that the quantities it keeps track of are sufficient to determine how those quantities will change. For example, the equations for every neuron (node) and synapse (weight) in a network are closed in this sense, whereas a description that records only the network's average firing rate generally is not because how the average changes with time depends on which neurons fire together and with what temporal dependencies, which the average does not record. A self-contained detailed internal description of a system, i.e., the equations for the state of the constituent parts, may generate emergent structure but contains no variables that correspond to it. Any coarse-grained description of the system extracted from such an internal description, such as a description of population activity or a set of mean-field equations, does have collective variables but generically fails to close exactly, because how the coarse variables evolve depends on correlations those variables do not capture \citep{ginzburg1994theory}. Those correlations depend in turn on higher-order correlations, and so on, with no stopping point short of the full internal description. Generically, then, no description is both self-contained and expressed in a set of collective variables. In this sense, we take emergence to be a meta-property of a complex system. It is defined relative to and dependent on a choice of descriptive level and observables, and that choice is not given by the equations of motion or dynamics. An internal mathematical description of the system is therefore insufficient, by itself, to identify emergence in it. Emergence needs to be observed and evaluated from `outside' the system. 

\noindent \textbf{Emergence in neural systems from a functional-analytic Schwartz distributional perspective.} One potential approach, possibly capable of evaluating the system from the `outside', is to leverage Schwartz distributions to `probe' (internal) descriptive mathematical models of neural dynamical systems. Schwartz distributions provide a rigorous technical framework within which such an `outside' evaluation could be formulated exactly, because the separation between the system and observer is by construction. A distribution is not defined by pointwise values of a function, but by the effect it has on smooth probe functions. The system is the distribution, the probe is the observer, and a measurement is a pairing that captures the effect between the probe and the system. Schwartz distributions have a long history in neuroscience \citep{perkel1967neuronal,Tuckwell1988,ErmentroutTerman2010,Knight1972,BrunelHakim1999,GerstnerKistler2002,dayan2001theoretical}, even if not always presented in a mathematically rigorous way. A distributional representation of action potentials as spikes is a mathematically formal and exact framework for understanding the dynamic structure of action potentials as discrete (digital) signaling events interacting with (analog) continuous physiological and biophysical variables. This representation is not merely a descriptive formalism; it provides an exact operational calculus for convolution, distributional differentiation, and distributional support, enabling closed-form analysis of spike train dynamics without discretization, rate approximation, or smoothing \citep{silva2026neuronal}. It supports the construction and analysis of action potentials beyond `internal' descriptive models based on the biophysics and physiology that produce them. 

While the representation of spikes as distributions is well established, what we propose here is to use the probes as an explicit observer of emergent structure, and to extend the distributional representation sequentially upwards to higher levels of organization within a neural system, both biological and artificial. For example, in the case of neurobiology, this would run from action potentials in individual neurons, to populations of neurons in circuits, to larger interconnected networks, and eventually to networks of brain regions. The idea is to probe models of neural dynamics for sets of specific signatures associated with emergent properties, defined entirely through distributional pairings. In this conceptualization, emergence is not a property of the neural dynamics alone, i.e., the strictly internal description, but rather of the pair formed by the dynamics and the probes, which together provide the necessary `outside' perspective. This is what could make emergence measurable and observable.

We do not attempt to develop the technical details further here, which is not the point of this commentary; the pattern is. Mathematics developed for other purposes can be used in new ways in neural dynamics and computation, with neurophysiology fixing the objects on which it acts, and (human) understanding as the guiding objective of the entire pursuit. In the AI-to-neuroscience direction, unlike neurobiological networks in the brain, artificial neural networks have a complete and manipulable internal description, in that every weight and every activation is observable and can be changed. Yet, such completeness has not made emergence in artificial networks easy to identify, which is the closure argument in practice. But it does mean that a proposed signature of emergence can be tested against the network's full microstructure and under arbitrary perturbations before it is applied to neurobiological data and neural systems where the complete internal description is unknown. The AI interpretability literature already interrogates networks with linear probes, linear functionals on activation vectors, which are the finite-dimensional counterpart of pairing a distribution with a test function \citep{alain2017understanding,belinkov2022probing}, and mean-field limits of wide artificial networks are weak limits of the same McKean--Vlasov type as those derived for populations of model neurons, although the former describe parameters during training and the latter neuronal states during activity \citep{mei2018mean,sirignano2020mean,baladron2012mean,bossy2015clarification}. Linear probes have not resolved the problem on their own. Whether the more general pairings proposed here can do so is an open question, to be tested as the research program is developed. 

In the neuroscience-to-AI direction, signatures of emergence that prove informative on neurobiological data could become instruments for deciding whether a capability or property in an artificial network is emergent in a way that does not depend on the choice of performance metric, specifically, at what order of interaction it resides, and at what scale it manifests, e.g., what network size, depth, activation density, or some other structural or dynamical parameter. At present, these types of questions have to be determined by evaluating benchmarks rather than by theoretical considerations \citep{wei2022emergent,schaeffer2023emergent}. Applying the same probes to both neurobiological and artificial systems would also make the stronger form of commensurability an empirical question by testing whether the same signatures and patterns occur in both, at the same orders of interaction and comparable scales. 

In both directions, then, the goal is understanding. Artificial networks would serve as a testing ground for methods and approaches with which to understand the brain, and neuroscience would provide methods and approaches with which to understand thinking machines. Neither the brain nor AI (depending on one's subjective views of the state of the technology) is lacking in capability. What is missing for both, however, is intelligible structure. It is also what makes the approach human-centric. What is probed, i.e., the object of study, is the brain or a thinking machine, but who chooses the probes, and so decides what to ask and at what level, is the investigator.

\section*{The Use of AI for NeuroAI}
What about the \textit{use} of AI to pursue NeuroAI? In their essay `Rethinking Mathematical Intuition in the Age of AI', Michael Friedman and Kati Kish Bar-On \citeyearpar{friedman2026rethinking} argue that what AI has changed in mathematical practice is the timing of intuition, not the need for it. Until now, mathematical intuition has necessarilty preceeded, and anticipated, a result, while increasingly with AI producing technical results, intuition is shifting to understanding results after a machine produces the construction of a proof in order to establish why the result holds and what it signifies. They also discuss `proof abundance', recently introduced by Terence Tao \citep{tao2026mathematics}, a volume of machine-generated, machine-checked arguments that exceeds the capacity of experts to absorb it. This raises the interesting question of whether similar arguments apply to technical developments and discoveries at the intersection of neuroscience and AI. The contrast is that in mathematics the objects of study are mathematical objects, which are in a very real way accessible to AI directly. In the context of the brain, neural computation, the mind, and AI, the objects of study are physical systems, computable relations, and philosophical considerations. Here, mathematics is used as a descriptive language and a technical toolbox, \textit{not} as the objects of study. There is an epistemological difference. In the neuroscience-to-AI direction, the mathematics and algorithms speak \textit{about} machine learning and AI. In any AI-to-neuroscience direction, the mathematics describes the operational structure and dynamics of physical processes (e.g., neural computation in the brain) and philosophical considerations (e.g., what the mind is) which are objects of study beyond the mathematics itself. A proof can be checked mechanically, whereas nothing comparable is able to verify that a model which fits or predicts the dynamics or outputs of neurobiological or artificial networks necessarily explains them. What counts as an explanation has to be judged beforehand, in the choice of what to describe and at what level, as in the case study above. If the goal is human understanding, there can therefore be no replacement for the \textit{a priori} intuition necessary to study and ultimately understand these objects. There is no equivalent of `proof abundance' in the sense of results that arrive already certified. The field has instead an abundance of data and predictive models that outpaces the concepts needed to interpret them. Again, this is a very human pursuit. AI absolutely can facilitate, and is facilitating, technical progress, as it is in many other fields. But within the framework we propose here, NeuroAI seeks an understanding of neuroscience, artificial intelligence, their intersections, and the broader physical, engineering, and philosophical implications of the synthesis that knowledge creates. In this context, NeuroAI asks meta-questions about the brain, the mind, and intelligence itself. Progress is only as good as and in service of human understanding.

As a thought experiment, one could imagine a future intelligence that claims to understand the brain's algorithms, how the mind really works and what it is, and, given that understanding, develops what seem like truly novel models and algorithms. It then claims to share and communicate such understanding to even more advanced AIs, which also claim total understanding, far beyond what any human can. Critically, such a superintelligent AI then \textit{shows} humans, in some empirical and understandable way by humans, an engineering output, result, or application that we agree cannot be achieved given our collective state of human understanding. In other words, humans are able to observe, confirm, and understand the \textit{what}, but not the \textit{how}. Suppose we grant, at that point, that such knowledge does exist, is real, and is beyond us. And, of course, it would not just apply to an understanding of the brain, the mind, and AI, but would almost certainly be true for any intellectual topic. 

Even if such a scenario materializes, the argument here, that the goal of NeuroAI is ultimately human understanding, does not change. It is a claim about what the field is for, not a claim that human minds are or need to be superior. Turing \citeyearpar{turing1950computing} anticipated that machines would eventually rival human intellect, and \citet{cambria2026artificial} argue that this has begun, yet the proposal here holds even if they are right. The central premise, stated in the introduction, is the difference between being given an answer and understanding it. A machine can give us a correct answer that we can confirm, as in the thought experiment above, but understanding \textit{why} it is correct is work we have to do ourselves \citep{thurston1994proof}. As we continue to attempt to understand neural networks and AI, we are experiencing this in real time. As discussed in the case study above, every weight and activation of an artificial network is available to the investigator, but the problem of understanding the network and how it is doing what it does remains. A machine's understanding, however real, would therefore not be ours. For NeuroAI in particular, that outcome would be a failure two times over, because the objects of study are ourselves and thinking machines. We would understand neither our own minds nor the machine that claims to understand them.

\section*{Concluding Comments}
The Grand Challenge for NeuroAI is continued deep technical progress, matched by a scientific and philosophical understanding of what that progress means for ourselves and the thinking machines we build, in silicon and in other substrates. Within this framing, the purpose of NeuroAI is not AI per se, but rather human understanding. This is not new. It has been at the very essence of NeuroAI since long before the label ever existed. It is the question that has joined logic, computation, the brain, and the mind for well over a hundred years, and the same (or at least similar) question now facing us with AI. A strict focus on ever-increasing capability at the expense of understanding ignores this, while taking it seriously makes understanding the measure of progress. Capability alone that outpaces our ability to interpret it is not an advance for NeuroAI. Human understanding as a standard does not halt technical progress; it sets its pace, one determined by what we can interpret and explain, not by what we can build. Importantly, to the extent that this standard carries over to how AI is developed more broadly, such a pace is likely also better aligned with the constraints that AI safety requires and with the efficient use of resources, including electric power and water. It also gives us the space to slow down and think deeply about the hardest question: how the biology and physiology of the brain give rise to emergent function, to cognition, and, to the extent we can grasp it, to the mind itself. Progress on this question would, by extension, also contribute to our understanding of neurological disorders and the development of potential treatments.

\bibliographystyle{gsilva-preprint}
\bibliography{neuroai_commentary}

\end{document}